\documentclass[nocompress]{spie} 

\usepackage{amsmath,amsfonts,amssymb}
\usepackage{graphicx}
\usepackage[table]{xcolor} 
\usepackage[colorlinks=true, allcolors=blue]{hyperref}
\usepackage{tabularx}
\usepackage{multirow}
\usepackage{multicol}
\usepackage{makecell}
\usepackage{booktabs}
\usepackage{subcaption}

\usepackage{orcidlink}
\usepackage{etoolbox}
\AtBeginEnvironment{thebibliography}{\setlength{\parskip}{-1.2ex plus 0.3ex minus 0ex}\setlength{\itemsep}{0pt}}
\AtBeginDocument{%
  \setlength{\abovedisplayskip}{4pt plus 2pt minus 2pt}%
  \setlength{\belowdisplayskip}{4pt plus 2pt minus 2pt}%
  \setlength{\abovedisplayshortskip}{2pt plus 2pt minus 1pt}%
  \setlength{\belowdisplayshortskip}{3pt plus 2pt minus 1pt}%
}
\newcolumntype{Y}{>{\centering\arraybackslash}X}

\title{Rule-Faithful Schema Filling for Subject-Aware Distractor Localization}

\author[a,d]{Cao-Tri Nguyen}
\author[a,d]{Nguyen-Khoa Luong}
\author[b,d]{Vinh-Tiep Nguyen\textsuperscript{*}}
\author[a,c,d]{Minh-Triet Tran}
\affil[a]{University of Science, Ho Chi Minh City, Vietnam}
\affil[b]{University of Information Technology, Ho Chi Minh City, Vietnam}
\affil[c]{John Von Neumann Institute, Ho Chi Minh City, Vietnam}
\affil[d]{Vietnam National University, Ho Chi Minh City, Vietnam}

\authorinfo{*tiepnv@uit.edu.vn}

\makeatletter
\renewcommand{\cite}{\@ifnextchar[{\CITE@with}{\CITE@without}}
\def\CITE@without#1{[\citen{#1}]}
\def\CITE@with[#1]#2{[\citen{#2}, #1]}
\makeatother

\begin{document}
\maketitle

\begin{abstract}
Subject-aware distractor localization labels candidate objects by following a published decision tree around a designated subject. This rule structure exposes a faithfulness failure in vision-language models. A model may describe evidence for one branch while emitting a label from another branch. We call this failure a schema violation because the output cannot be faithfully recomposed under the task schema. We propose audit-guided schema filling, a rule-faithful framework that separates visual judgment from rule composition. The study treats rule faithfulness and visual accuracy as separate targets. Schema filling eliminates branch-level contradictions by deterministic recomposition, while visual judgment errors remain possible. We also distinguish a conservative strict schema from a softer attention-oriented operating point. This design makes recall trade-offs explicit inside a rule-defined visual localization task. Overall, schema filling provides a scoped correction layer for faithful decision-tree execution in SADL.

\end{abstract}

\section{Introduction}

\begin{figure*}[t]
    \centering
    \includegraphics[width=\textwidth]{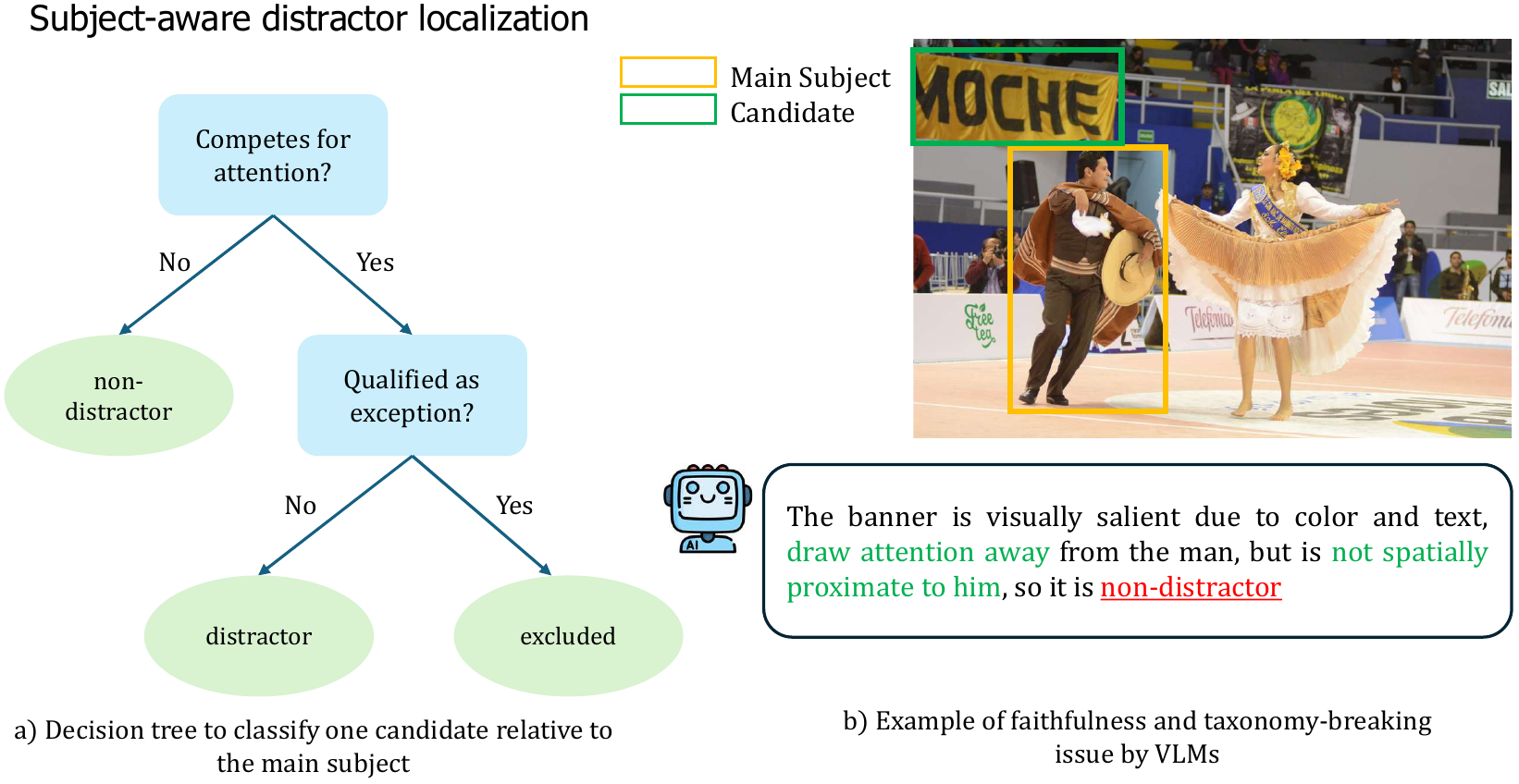}
    \caption{SADL as a decision tree. (a)~The task first checks attention competition, then checks exclusions only after competition holds. (b)~The model says the candidate draws attention away from the subject, yet outputs non-distractor. This violates the tree because attention competition leaves the non-distractor branch.}
    \label{teaser}
\end{figure*}

Subject-aware distractor localization (SADL) is an emerging computer vision task that identifies objects drawing attention away from a designated subject. Recent work~\cite{nguyen2026sadl} formulates this task as a staged Boolean composition over eight visual predicates (Fig.~\ref{teaser}(a)). This formulation requires vision models to follow a structured reasoning procedure across a sequence of dependent logical decisions. However, despite recent advances in visual reasoning, modern vision-language models (VLMs) still struggle to execute such procedures faithfully and consistently~\cite{nguyen2026sadl, tong2024eyeswideshut, zhang2024consistency}. We refer to this failure mode as a \emph{schema violation}, in which the VLM's emitted structured output cannot be faithfully composed by the task rule. As illustrated in Fig.~\ref{teaser}(b), a model may correctly recognize that a visually dominant object distracts from the subject, yet still assign it a contradictory negative label. Such discrepancies indicate that accurate perception alone does not guarantee logically consistent outcomes in compositional visual tasks~\cite{tong2024eyeswideshut, zhang2024consistency, wu2024logicalloop, tian2025crosscheck}.

Several existing approaches attempt to mitigate these inconsistencies through explicit reasoning decomposition or constrained inference. Questioner--answerer pipelines~\cite{khan2023decomposition, xu2025bpde, you2023idealgpt} decompose reasoning into independent inference calls before aggregating intermediate answers; however, unconstrained aggregation can still reintroduce the same compositional failures that decomposition aims to prevent. Specification-driven approaches~\cite{mohamud2025hierarchical} enforce task execution through predefined rules and structured runtime constraints, but often require domain-specific fine-tuning that limits their practical zero-shot applicability. Neuro-symbolic frameworks~\cite{yi2018nsvqa, amizadeh2020neurosymbolic} go further by separating a specialized perception module from explicit symbolic operators, but this separation is rigid and reduces the open-ended generalization benefits offered by modern VLMs. In contrast, our framework leaves perception and intermediate reasoning to a single VLM call and externalizes only the final Boolean composition, which the benchmark already publishes as a Boolean rule.

We propose an \emph{audit-guided schema filling} strategy that improves rule faithfulness by decoupling VLM-based intermediate assessment from deterministic execution. The VLM produces structured judgments in a single forward pass, and a post-processor applies the published task logic to obtain the final label. Our main configuration uses a strict schema derived from a small audit subset disjoint from all main evaluation cases. We additionally report a soft attention variant as a secondary operating point. This variant contextualizes recall trade-offs without changing the central method.

Our contributions are summarized below.
\begin{itemize}
  \item We introduce audit-guided schema filling for SADL, which decouples VLM predicate assessment from deterministic task execution within one inference call.
  \item We instantiate the strict schema from a separate audit subset selected through three-run output stability. The audit subset remains disjoint from the main evaluation cases.
  \item We evaluate the resulting procedure across two open-weight VLM families and one frontier VLM. Predicate diagnostics further indicate when the optional soft attention rule improves recall.
\end{itemize}

\section{Related Work}

\subsection{Decomposition for Compositional Visual Reasoning}

Prior work often improves compositional visual reasoning through decomposition of intermediate decisions.
These methods differ mainly in how they compose those intermediate decisions.
Questioner-answerer frameworks~\cite{khan2023decomposition, xu2025bpde, you2023idealgpt} answer decomposed visual sub-questions across multiple inference calls.
Specification-driven and neuro-symbolic approaches externalize composition through reasoning structures or symbolic execution~\cite{mohamud2025hierarchical, yi2018nsvqa, amizadeh2020neurosymbolic}.

Our framework is closest to specification-driven methods, but differs in three ways.
It requires no fine-tuning and derives the schema from a disjoint stability-filtered audit subset.
It also completes the full reasoning process within a single inference call.
Elmansoury et al.~\cite{elmansoury2025decomposing} show that multi-call decision trees can underperform direct classification.
Their result suggests that decomposition alone leaves faithful composition unresolved.
Our framework combines predicate decomposition with deterministic post-composition of the published rule.
The VLM provides intermediate judgments, while the post-processor enforces the published rule.

\subsection{Single-Call Structured Inference}

Our framework follows single-call structured inference methods such as SPIRES~\cite{caufield2023spires}.
These methods ask models to populate predefined schemas for later deterministic processing.
We adapt this paradigm to rule-defined visual classification under the SADL taxonomy.
We also introduce audit-guided schema design for labels produced by the SADL rule.
Our approach also relates to function-calling and grammar-constrained decoding methods~\cite{geng2023grammar}.
Those methods encourage models to produce outputs that conform to predefined schemas.
VisProg~\cite{gupta2023visprog} and ViperGPT~\cite{suris2023vipergpt} support deterministic visual reasoning through program generation and tool execution.
Our framework predicts structured intermediate judgments directly within the VLM response.
It avoids executable code generation and external visual tools during inference.
The deterministic component is limited to the rule published with the task.

\subsection{Rationale Auditing for Schema Design}

Recent work studies whether model explanations align with final answers~\cite{zhang2024consistency, wu2024logicalloop, tian2025crosscheck}.
We use rationales for the narrower goal of schema design.
The audit identifies stable mismatches between emitted evidence, predicate fields, and task labels.
It then converts those patterns into global schema choices for evaluation.
This distinction matters especially for the visual-saliency predicate F1 in SADL.
Comparative prompting can sharpen relative visual judgments between two candidate objects~\cite{qin2024pairwise, zheng2023judging, liusie2024comparative, kil2024compbench}.
However, strict comparison against the subject can miss candidates that still compete for attention.
We therefore treat the comparative field as the high-precision default.
Secondary attention signals are used only in the optional soft-attention operating point.

\begin{figure*}[b]
    \centering
    \includegraphics[scale=0.42]{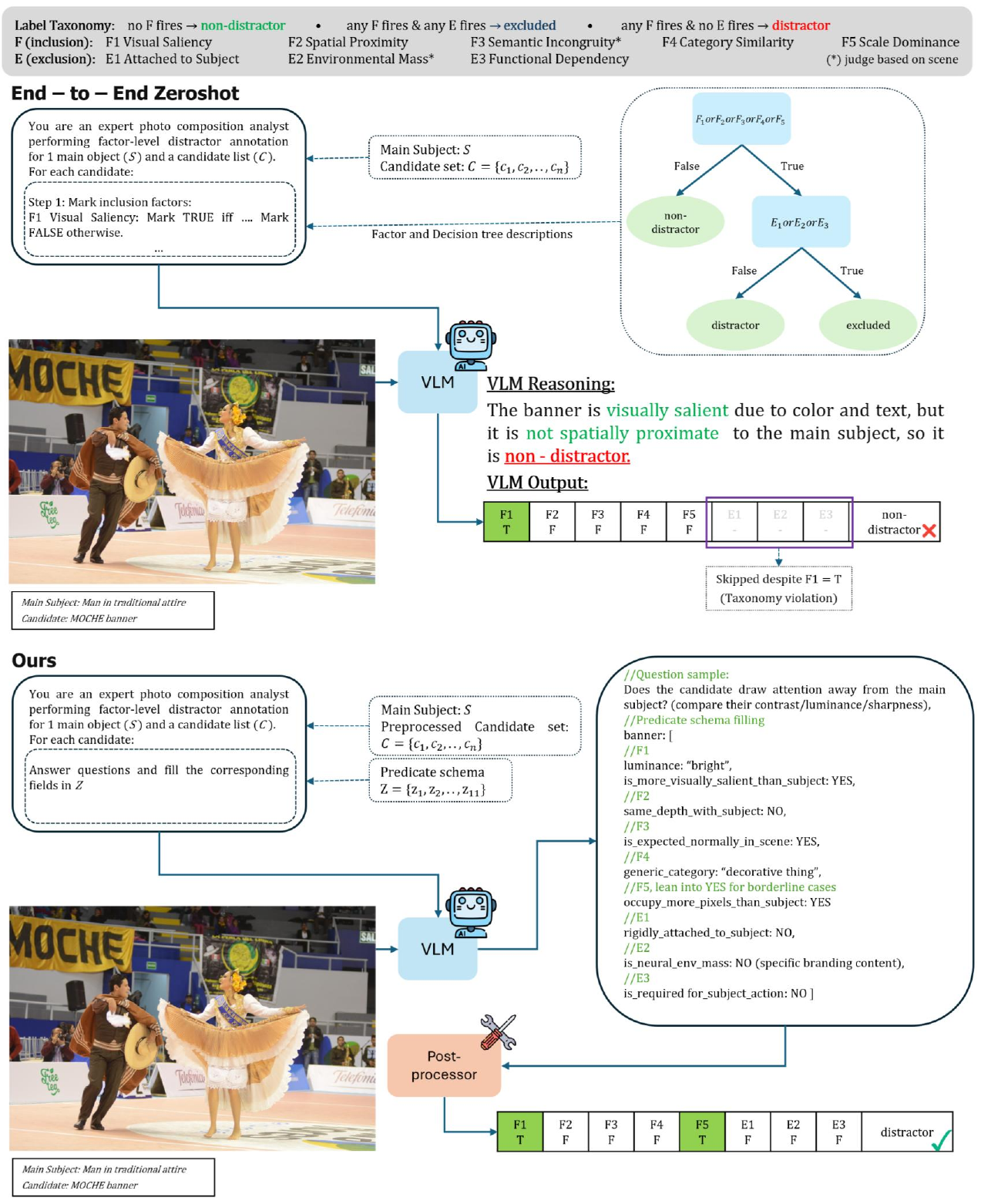}
    \caption{Direct prompting and schema filling for SADL. Direct prompting asks the VLM to judge predicates and compose the label. Schema filling keeps predicate judgments in the VLM output and recomposes the final label with the published rule.}
    \label{method}
\end{figure*}

\section{Method}

\subsection{Problem Formulation}
\label{secproblem}

We now expand the decision tree from Fig.~\ref{teaser}(a) into the SADL predicate rule.
An image $I$ contains a subject $S$ and candidates $C=\{c_1,\ldots,c_n\}$.
Each candidate receives one label from \{\emph{distractor}, \emph{excluded}, \emph{non-distractor}\} under the SADL taxonomy.
SADL assigns each label through eight visual predicates defined by the benchmark~\cite{nguyen2026sadl}.
F1 denotes visual saliency, F2 spatial proximity, F3 semantic incongruity, F4 categorical similarity, and F5 scale dominance.
E1, E2, and E3 denote subject-attribute, environmental-fit, and functional-dependency exclusions.

The first five predicates define the inclusion branch, and the last three define the exclusion branch.
We denote their disjunctions by $I(c_i)$ and $X(c_i)$, called the inclusion and exclusion gates.
To avoid ambiguity, F1 denotes the visual-saliency predicate used by SADL.
The subscripted $F_1$ denotes the harmonic mean of precision and recall.
\begin{align}
  I(c_i) &= p_1(I,S,c_i) \lor \cdots \lor p_5(I,S,c_i), \\
  X(c_i) &= p_6(I,S,c_i) \lor p_7(I,S,c_i) \lor p_8(I,S,c_i).
\end{align}
The final label follows the two gates in the decision rule below.
\begin{equation}
  \hat{y}_i =
  \begin{cases}
    \text{non-distractor} & \text{if } \lnot I(c_i), \\
    \text{excluded} & \text{if } I(c_i) \land X(c_i), \\
    \text{distractor} & \text{if } I(c_i) \land \lnot X(c_i).
  \end{cases}
  \label{eqlabel}
\end{equation}
A direct baseline asks the model to predict the predicates and the final label together, using a procedural task-definition prompt $P_{\text{task}}$ at inference time.
\begin{equation}
  \hat{y}_i = \mathrm{VLM}(I,S,c_i,P_{\text{task}}).
  \label{eqdirect}
\end{equation}
This leaves the final decision unconstrained by the published rule, so the emitted label can disagree with the emitted predicates; our framework replaces it with structured schema filling.
The VLM first populates a structured schema under prompt $P_{\text{schema}}$.
\begin{equation}
  Z_i = \mathrm{VLM}(I,S,c_i,P_{\text{schema}}).
  \label{eqschema}
\end{equation}
A deterministic post-processor $f$ maps schema fields to predicates and applies Equation~\eqref{eqlabel}.
\begin{equation}
  \hat{y}_i = f(Z_i).
\end{equation}

This deterministic mapping ensures the final label is always consistent with the emitted predicates, eliminating schema violations by construction (Table~\ref{tabmain}). There might be a minor concern of unparsable outputs due to buffering or truncation, but we force a retry until the required fields parse, ensuring these artifacts do not contribute to the schema-violation count. Fig.~\ref{method} illustrates the difference between direct prompting and our schema-filling framework.

\subsection{Audit-to-Schema Mapping}
\label{secaudit}

The benchmark provides ground-truth labels for all eight predicates, which the audit uses as its comparison target~\cite{nguyen2026sadl}.
We run the audit on $300$ images stratified by ground-truth class, disjoint from the candidates in Table~\ref{tabmain} and excluded from the main-table counts.
The audit then proceeds in four steps. We (i)~\emph{elicit} schema fields and a short rationale from the VLM for each candidate, repeated three times; (ii)~\emph{stabilize} by keeping the $217$ images whose fields agree across runs, since greedy decoding can still drift under serving-side nondeterminism; (iii)~\emph{select}, per predicate, the field representation (boolean, decomposed, or categorical) that best agrees with the ground-truth predicate, or the structure the rule already fixes; and (iv)~\emph{gate} F1 by admitting only secondary attention cues that clear the fixed thresholds below. Table~\ref{tabaudit} reports the audit evidence behind these mappings.

\textbf{F1 visual saliency.}
The strict comparative field asks whether the candidate is more prominent than the subject, which is precise and conservative for SADL F1; because the benchmark also accepts candidates that merely compete for attention, we keep strict F1 as the default and evaluate a soft variant only as a secondary operating point.
\begin{equation}
\hat{F}^{\mathrm{strict}}_1 = s_{\mathrm{cmp}},
\qquad
\hat{F}^{\mathrm{soft}}_1 = s_{\mathrm{cmp}} \lor b_{\mathrm{bright}} \lor r_{\mathrm{contrastive\_cue}}.
\label{eqf1mappings}
\end{equation}
Here $b_{\mathrm{bright}}$ marks visually bright candidates and the rationale cue marks cases where the model notes saliency while rejecting F1.
A cue joins the soft variant only if, before evaluation, it beats the ground-truth F1 base rate and clears three fixed thresholds (lift $\geq 1.10$, false-negative coverage $\geq 40\%$, TN-FPR $\leq 40\%$; all defined in Table~\ref{tabaudit}).
These accepted cues feed only the optional calibration analysis and stay outside the strict main method, framing soft attention as a recall-oriented trade-off.

\textbf{Other predicates.}
F2 exposes SADL's three proximity checks, shared depth, immediate vicinity, and unobstructed space, as a conjunction that is less permissive than direct prompting.
F4 and F5 are read from emitted category equality and an ordinal scale field, making otherwise opaque similarity judgments explicit and auditable while leaving them to the VLM.
F3, E1, E2, and E3 stay single booleans, since the audit found no stable substructure, which keeps the schema compact for single-call inference.

\begin{table}[t]
  \centering
  \small
  \setlength{\tabcolsep}{4pt}
  \renewcommand{\arraystretch}{1.05}
  \rowcolors{2}{gray!6}{white}
  \caption{Audit evidence used for schema design. The F1 base rate is $54.2\%$. Precision measures fired-signal agreement with GT F1. Lift divides precision by the base rate. FN coverage measures recovery of strict-comparative misses. TN-FPR measures firing on conservative F1 true negatives. The union fires when either accepted cue fires. F4 reports category-equality precision and recall. F5 reports GT-F5-positive share within each scale bucket.}
  \label{tabaudit}
  \begin{tabular}{@{}p{0.27\linewidth}p{0.42\linewidth}p{0.23\linewidth}@{}}
    \toprule
    Predicate or signal & Audit evidence & Design decision \\
    \midrule
    F1 threshold rule & lift $\geq 1.10$, FN coverage $\geq 40\%$, TN-FPR $\leq 40\%$ & fixed before evaluation \\
    F1 strict comparative & P $=84.9\%$, lift $1.57\times$ & default attention gate \\
    F1 bright candidate cue & P $=71.7\%$, lift $1.32\times$, FN cov.\ $41.7\%$, TN-FPR $21.7\%$ & accepted for soft attention \\
    F1 contrastive rationale cue & P $=63.7\%$, lift $1.18\times$, FN cov.\ $44.6\%$, TN-FPR $27.7\%$ & accepted for soft attention \\
    F1 accepted cue union & P $=66.9\%$, lift $1.23\times$, FN cov.\ $59.0\%$, TN-FPR $36.6\%$ & optional operating point \\
    F1 rejected cues & sharp TN-FPR $55.7\%$; mid-luminance P $44.2\%$; large-area FN cov.\ $15.4\%$ & excluded from schema \\
    F2 proximity & depth, vicinity, and unobstructed space must all hold per~\cite{nguyen2026sadl} & conjunctive mapping \\
    F4 categorical equality & P $=87.5\%$, R $=95.2\%$ against GT F4 & derive from categories \\
    F5 scale bucket & smaller $11.1\%$, similar $29.4\%$, larger $66.7\%$ & larger bucket predicts F5 \\
    \bottomrule
  \end{tabular}
\end{table}

\section{Experiments}

\subsection{Setup}

We evaluate on the main split of the SADL benchmark~\cite{nguyen2026sadl}.
After removing the audit subset, the evaluation set contains 700 images and 1{,}789 cases.
The split contains approximately $13$k candidate objects for the evaluation.
We test four Qwen3-VL sizes, Gemini-2.5-Pro, and Llama-4-Scout.
Each model uses direct zero-shot prompting and strict schema filling.
Both modes use a fixed prompt template, and all calls use greedy decoding.
Main-table runs use single-run greedy decoding, so we avoid interpreting differences below one percentage point.

We report per-class recall (D-Rec, E-Rec, N-Rec) and their unweighted mean ($AR = (\text{D-Rec} + \text{E-Rec} + \text{N-Rec})/3 $) as the main metric. In addition, we also consider the geometric mean of D-Rec. and E-Rec. (DE-GMean) to capture the balance between the two positive classes, as well as the number of schema violations to measure the faithfulness of the model's outputs to the task schema.

\subsection{Main Results}
\label{secmain}

\begin{table*}[t]
  \centering
  \small
  \setlength{\tabcolsep}{8pt}
  \renewcommand{\arraystretch}{1.05}
  \rowcolors{2}{gray!6}{white}
  \caption{Main results after removing the audit subset. \emph{Ours} denotes strict schema filling. Schema violations count unfaithful outputs as defined in Section~\ref{secproblem}. Best AR per model is in bold.}
  \label{tabmain}
  \begin{tabular}{@{}llcccccc@{}}
    \toprule
    Model & Method & AR $\uparrow$ & DE-GMean $\uparrow$ & D-Rec $\uparrow$ & E-Rec $\uparrow$ & N-Rec $\uparrow$ & Schema viol. $\downarrow$ \\
    \midrule
    Qwen3-VL-235B & zero-shot & 63.5 & 64.5 & 65.6 & 63.4 & 61.4 & 2{,}833 \\
    Qwen3-VL-235B & ours      & \textbf{68.7} & 65.5 & 68.4 & 62.8 & 74.8 & 0 \\
    Qwen3-VL-32B  & zero-shot & 56.2 & 63.0 & 78.8 & 50.4 & 39.5 & 3{,}964 \\
    Qwen3-VL-32B  & ours      & \textbf{67.2} & 65.7 & 74.9 & 57.6 & 69.0 & 0 \\
    Qwen3-VL-30B-A3B & zero-shot & 52.6 & 40.2 & 76.1 & 21.2 & 60.5 & 4{,}472 \\
    Qwen3-VL-30B-A3B & ours      & \textbf{60.2} & 68.5 & 79.3 & 59.1 & 42.2 & 0 \\
    Qwen3-VL-8B   & zero-shot & 41.5 & 38.4 & 92.6 & 15.9 & 15.9 & 4{,}050 \\
    Qwen3-VL-8B   & ours      & \textbf{61.7} & 57.1 & 63.8 & 51.1 & 70.1 & 0 \\
    Gemini-2.5-Pro & zero-shot & \textbf{68.3} & 72.3 & 72.1 & 72.6 & 60.3 & 1 \\
    Gemini-2.5-Pro & ours      & 67.6 & 71.5 & 69.9 & 73.1 & 59.7 & 0 \\
    Llama-4-Scout & zero-shot & 52.9 & 55.3 & 64.0 & 47.8 & 46.8 & 3{,}401 \\
    Llama-4-Scout & ours      & \textbf{63.9} & 62.8 & 60.0 & 65.8 & 66.0 & 0 \\
    \bottomrule
  \end{tabular}
\end{table*}

Table~\ref{tabmain} shows that schema filling eliminates schema violations on every model and improves AR across all Qwen3-VL rows and Llama-4-Scout. The elimination is structural: the large direct-prompting counts are dominated by unfaithful label--predicate contradictions, which schema filling removes by construction (Section~\ref{secproblem}). Gemini-2.5-Pro provides a boundary case because direct prompting already produces only one schema violation, which our method also removes. Its nearly unchanged AR limits the AR improvement to settings with repairable inconsistency or branch imbalance.

\section{Ablation Study}

\subsection{Stage Ablation}
\label{secablation}

\begin{table*}[t]
  \centering
  \small
  \setlength{\tabcolsep}{8pt}
  \renewcommand{\arraystretch}{1.05}
  \rowcolors{2}{gray!6}{white}
  \caption{Stage ablation on Qwen3-VL-235B. The post-processor repairs direct-prompt predicates without changing upstream outputs. The soft variant changes only the F1 mapping.}
  \label{tabablation}
  \begin{tabular}{@{}lcccccc@{}}
    \toprule
    Configuration                                & AR $\uparrow$ & DE-GMean $\uparrow$ & D-Rec $\uparrow$ & E-Rec $\uparrow$ & N-Rec $\uparrow$ & Schema viol. $\downarrow$ \\
    \midrule
    zero-shot baseline                           & 63.5 & 64.5 & 65.6 & 63.4 & 61.4 & 2{,}833 \\
    + post-processor only                        & 65.4 & 62.4 & 74.1 & 52.5 & 69.6 & 2{,}833 \\
    + schema fill, strict                        & \textbf{68.7} & 65.5 & 68.4 & 62.8 & 74.8 & 0 \\
    + schema fill, soft                          & 65.9 & 70.2 & 78.5 & 62.8 & 56.4 & 0 \\
    \bottomrule
  \end{tabular}
\end{table*}

Table~\ref{tabablation} separates deterministic repair, schema elicitation, and soft F1 calibration.
Post-processing alone yields rule-consistent labels but leaves the model's own emission unfaithful, so its violation count is unchanged.
Strict schema filling changes the requested fields and removes the violations entirely.
The soft variant shifts the operating point toward distractor recall.
Its violation count also stays at zero, since it changes only the F1 mapping and not whether a label is emitted.

\subsection{Predicate Diagnostics and Calibration}
\label{secperfactordiscussion}

\begin{table*}[t]
  \centering
  \small
  \setlength{\tabcolsep}{8pt}
  \renewcommand{\arraystretch}{1.05}
  \rowcolors{2}{gray!6}{white}
  \caption{Predicate diagnostics on Qwen3-VL-235B under the strict schema. $\Delta F_1$ is measured against the zero-shot baseline.}
  \label{tabperfactor}
  \begin{tabular}{@{}l ccc ccc c@{}}
    \toprule
    & \multicolumn{3}{c}{zero-shot} & \multicolumn{3}{c}{Ours} & \\
    \cmidrule(lr){2-4} \cmidrule(lr){5-7}
    Predicate & P $\uparrow$ & R $\uparrow$ & $F_1$ $\uparrow$ & P $\uparrow$ & R $\uparrow$ & $F_1$ $\uparrow$ & $\Delta F_1$ $\uparrow$ \\
    \midrule
    F1 visual saliency        & 89.6 & 32.5 & 47.7 & 85.0 & 27.7 & 41.8 & $-5.9$ \\
    F2 spatial proximity      & 77.2 & 97.4 & 86.1 & 94.7 & 85.4 & 89.8 & $+3.7$ \\
    F3 semantic incongruity   & 27.3 & 24.4 & 25.8 & 35.6 & 26.9 & 30.6 & $+4.8$ \\
    F4 categorical similarity & 78.9 & 89.2 & 83.8 & 90.0 & 95.5 & 92.7 & $+8.9$ \\
    F5 scale dominance        & 70.2 & 41.9 & 52.5 & 66.9 & 54.9 & 60.3 & $+7.8$ \\
    E1 subject attribute      & 32.2 & 77.8 & 45.5 & 29.4 & 87.9 & 44.1 & $-1.4$ \\
    E2 environmental fit      & 36.9 & 48.9 & 42.1 & 50.6 & 39.2 & 44.1 & $+2.0$ \\
    E3 functional dependency  & 49.6 & 47.2 & 48.4 & 41.0 & 83.1 & 54.9 & $+6.5$ \\
    \bottomrule
  \end{tabular}
\end{table*}

\begin{table*}[t]
  \centering
  \small
  \setlength{\tabcolsep}{6pt}
  \renewcommand{\arraystretch}{1.05}
  \rowcolors{2}{gray!6}{white}
  \caption{Strict and soft F1 operating points. Each entry reports strict / soft. Soft F1 uses only accepted audit cues and leaves all other mappings fixed. Downstream columns show the resulting recall trade-off.}
  \label{tabf1calib}
  \resizebox{\textwidth}{!}{%
    \begin{tabular}{@{}l *{8}{c}@{}}
    \toprule
    Model & P $\uparrow$ & R $\uparrow$ & $F_1$ $\uparrow$ & AR $\uparrow$ & DE-GMean $\uparrow$ & D-Rec $\uparrow$ & E-Rec $\uparrow$ & N-Rec $\uparrow$ \\
    \midrule
    Qwen3-VL-235B & 85.0 / 67.5 & 27.7 / 70.3 & 41.8 / 68.8 & 68.7 / 65.9 & 65.5 / 70.2 & 68.4 / 78.5 & 62.8 / 62.8 & 74.8 / 56.4 \\
    Qwen3-VL-32B  & 88.2 / 66.4 & 24.5 / 72.9 & 38.3 / 69.5 & 67.2 / 63.1 & 65.7 / 69.9 & 74.9 / 84.9 & 57.6 / 57.6 & 69.0 / 47.0 \\
    Qwen3-VL-30B-A3B & 87.3 / 70.3 & 19.2 / 70.4 & 31.5 / 70.3 & 60.2 / 58.4 & 68.5 / 71.1 & 79.3 / 85.6 & 59.1 / 59.1 & 42.2 / 30.4 \\
    Qwen3-VL-8B   & 95.0 / 70.9 & 11.5 / 60.6 & 20.6 / 65.4 & 61.7 / 58.8 & 57.1 / 63.0 & 63.8 / 77.8 & 51.1 / 51.1 & 70.1 / 47.5 \\
    Gemini-2.5-Pro  & 82.4 / 69.6 & 40.3 / 58.1 & 54.1 / 63.4 & 67.6 / 64.4 & 71.5 / 73.6 & 69.9 / 73.6 & 73.1 / 73.6 & 59.7 / 46.0 \\
    \bottomrule
  \end{tabular}}
\end{table*}

Table~\ref{tabperfactor} shows that strict schema filling improves predicates unevenly.
F2, F4, F5, and E3 gain most, from the conjunctive proximity mapping and the categorical and ordinal fields, while E1 stays weak and strict F1 loses recall.
The F1 drop reflects the mismatch between comparative prominence and SADL's softer attention competition, which is why we treat soft F1 as a recall-oriented diagnostic.
The same mechanism drives class-level recall: when inclusion predicates fire more often, candidates leave the non-distractor branch, so D-Rec or E-Rec can rise while N-Rec falls, and AR should therefore be read alongside class-level recall.

Table~\ref{tabf1calib} confirms the trade-off: soft F1 improves attention-gate recall but usually lowers AR and N-Rec, so we keep strict schema filling as the main method and read soft F1 only as the recall cost of broader attention matching.

\section{Limitations and Conclusion}
\label{seclimitations}

\textbf{Faithfulness guarantee.}
Rule faithfulness is structural: because the label is a deterministic function of the predicate fields, unfaithful outputs cannot occur.
The guarantee does not cover field correctness or downstream class behavior, which the VLM still drives, and parsing failures are handled by forced retries as an engineering rather than a reasoning concern.

\textbf{Evaluation scope.}
Our evidence spans four Qwen3-VL sizes, a second open-weight family (Llama-4-Scout), and one frontier model (Gemini-2.5-Pro), which share the broad pattern but support only a capability-dependent claim, leaving broad model-family generalization to future work.
Stronger claims also need a wider baseline set, such as a self-check prompt that tests whether the failure is prompt-level and a multi-call predicate baseline that tests whether any decomposition plus composition suffices.

\textbf{Beyond SADL.}
The schema is specific to the SADL rule, so a new task requires a new audit; since each predicate choice already reduces to fixed thresholds, prompting an LLM to propose candidate decompositions from the rule and rationales would automate the remaining manual step and port the framework with only its rule and a small labeled subset~\cite{zhang2024edc, caufield2023spires}.
Faithful composition is also independent of tree depth, because the VLM emits only leaf predicates while the post-processor executes the rule, unlike multi-call traversal whose per-node errors accumulate~\cite{elmansoury2025decomposing, patel2024multilogieval}; richer dynamic trees can emit all predicates and prune, or iterate schema filling per active branch at extra call cost.

\textbf{Conclusion.}
SADL exposes a rule-faithfulness weakness in direct VLM prompting: a model can emit plausible predicate evidence yet compose a label that violates the task taxonomy.
Audit-guided schema filling removes this failure by separating predicate emission from deterministic rule execution, a lightweight layer that needs no fine-tuning or multi-call reasoning.
The gains are largest for open-weight models whose direct prompting is inconsistent or branch-imbalanced and smallest for an already-consistent frontier model, so we read schema filling as a scoped rule-faithfulness correction for SADL rather than a universal accuracy gain.

\textbf{Acknowledgments}: This research is funded by Vietnam National University HoChiMinh City (VNU-HCM) under grant number B2026-26-03. The authors would like to acknowledge Saigon AI Hub, jointly established by VNG Group and Vietnam National University HoChiMinh City, for providing computing infrastructure, resources, and a collaborative research environment that supported this work.

\begingroup
\small
\bibliography{bibliography} 
\bibliographystyle{spiebib}  
\endgroup

\end{document}